\documentclass[letterpaper,10pt,conference]{ieeeconf}
\IEEEoverridecommandlockouts
\usepackage[utf8]{inputenc}
\usepackage[T1]{fontenc}
\usepackage{amsmath,amssymb,bm}
\usepackage{graphicx,booktabs,tabularx}
\usepackage{caption}
\usepackage{xcolor}
\usepackage[normalem]{ulem}
\ifdefined\CleanSubmission
  \newcommand{\fDelete}[1]{}
  
\else
  \newcommand{\fDelete}[1]{\textcolor{red}{\sout{#1}}}
  
\fi
\usepackage{cite}
\usepackage[draft]{hyperref}
\graphicspath{{figures/}}

\title{YOMO: You Only Move Once \\ Grasping While Moving}
\author{Ramy Kachwaa$^{1}$, Ibrahim Alsarraj$^{1}$, Yuhao Zephyrwang$^{1}$, Fares Abu-Dakka$^{2}$, Ke Wu$^{1}$, and Abdalla Swikir$^{1}$%
\thanks{$^{1}$Mohamed bin Zayed University of Artificial Intelligence (MBZUAI), Abu Dhabi, UAE. E-mail: \{ramy.kachwaa, ibrahim.alsarraj, yuhao.zephyrwang, ke.wu, abdalla.swikir\}@mbzuai.ac.ae}%
\thanks{$^{2}$New York University Abu Dhabi (NYUAD), Abu Dhabi, UAE. E-mail: fa2656@nyu.edu}}

\begin{document}
\IEEEaftertitletext{%
  \noindent\begin{minipage}{\textwidth}
  \centering
  \includegraphics[width=0.74\linewidth]{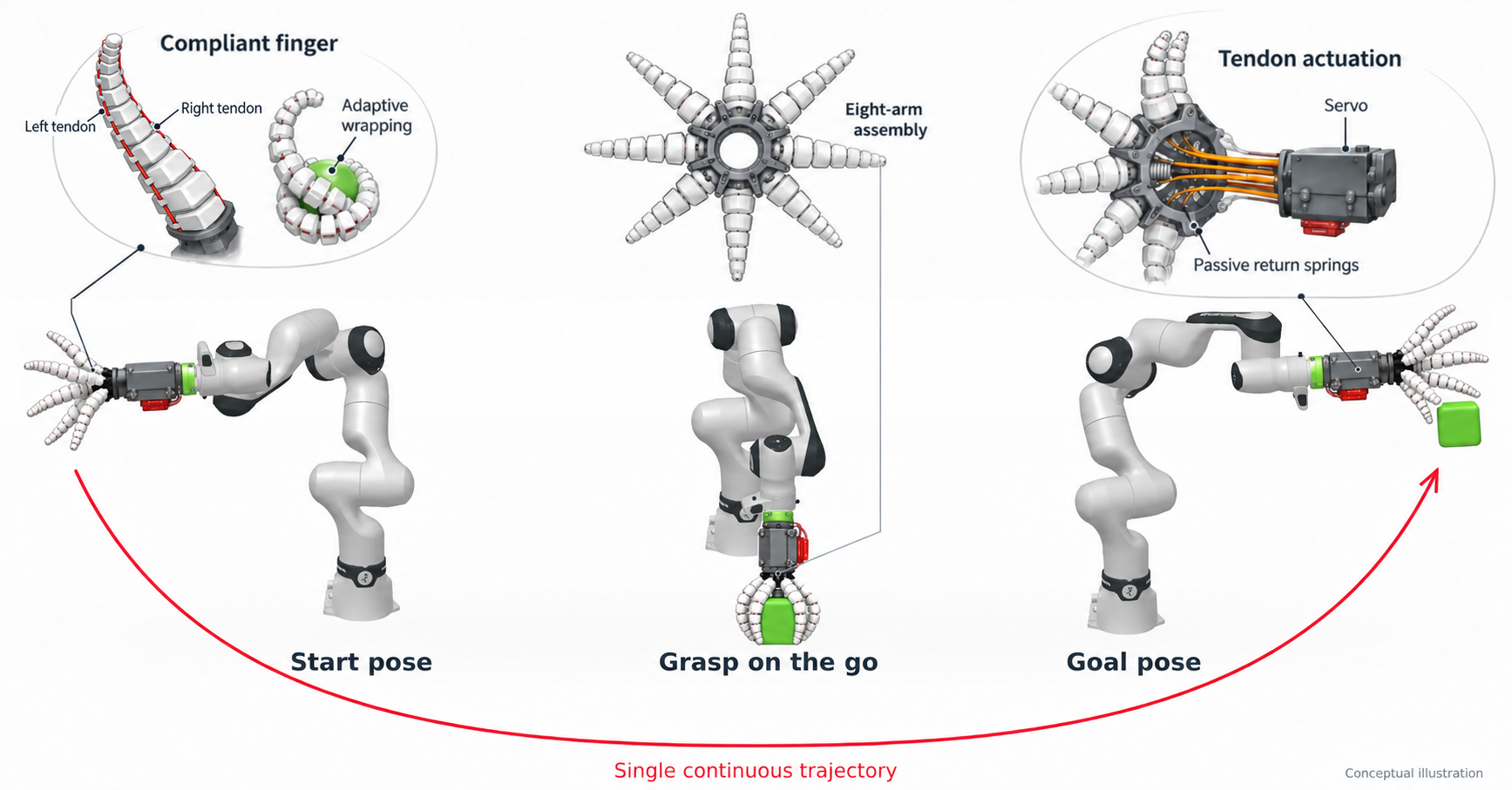}
  \captionof{figure}{YOMO coordinates a fixed-base manipulator and an eight-finger soft gripper to acquire an initially stationary object during a continuous start--grasp--goal motion. Tendon-driven closure produces wrapping, and springs assist reopening at the goal. Conceptual overview with AI-assisted robot illustrations; physical executions are shown in Fig.~\ref{fig:video}.}
  \label{fig:overview}
  \end{minipage}\vspace{0.4\baselineskip}}
\maketitle

\begin{abstract}
In a conventional stop-and-grasp sequence, the arm approaches
an object, stops while the gripper closes, and then carries
the object to its destination. To overlap acquisition with
transport, we present YOMO (You Only Move Once), a strategy
that coordinates a fixed-base manipulator with an
octopus-inspired soft gripper. Object geometry defines a
grasp via point on a continuous Cartesian trajectory, and
the planned arrival time at this point provides the reference
for anticipatory tendon-driven closure. An empirical diameter-dependent correction adjusts
the closing lead. The coordinated motion and closure
allow the fingers to wrap around the object as the
arm advances. The trajectory
and closing schedule are fixed before execution, while
robot-state feedback tracks the planned arm motion.
Across 120 trials on a Franka Research 3 with three objects,
YOMO achieves 93.3\% grasp success, compared with 95.0\%
for stop-and-grasp, and in this comparison, reduces mean motion-to-goal time
by 60.6\%. Recorded executions and measured tool motion
show enclosure and transport during continued arm motion.
A controlled 180-trial simulation study evaluates retention under shared commanded trajectories.
\end{abstract}
\begin{keywords}
Soft grippers, grasping during motion, compliant manipulation,
trajectory planning.
\end{keywords}

\section{Introduction}
\label{sec:introduction}


A stop-and-grasp sequence separates approach, gripper closure,
and transport. The arm reaches the object, waits while the
fingers establish a grasp, and then moves toward the destination.
Overlapping closure with arm motion can shorten this sequence.
The challenge is to secure an initially stationary object
while the gripper continues moving relative to it.

The timing of enclosure matters. Closing too early can prevent
the object from entering between the fingers; closing too late
can leave it unsecured as the arm passes. Contact may also
translate or rotate the object during acquisition. Soft fingers
can bend around contacted surfaces and progressively wrap
around the object, accommodating changes in the contact geometry.
This makes compliant enclosure a useful mechanism for grasp
formation during motion.

YOMO (You Only Move Once) coordinates this process through
a shared spatial and temporal reference. An object observation
defines a grasp via point that the arm crosses with nonzero
commanded velocity. The planned arrival time at that point
anchors gripper actuation, with an object-size correction
adjusting how early closure begins. The fingers enclose the
object while the arm continues toward the transport goal.
Object geometry is obtained before execution; robot-state
feedback tracks the planned motion, while the acquisition
trajectory and closing schedule remain fixed.
Figures~\ref{fig:overview} and \ref{fig:video} show the
approach and physical executions.

\begin{figure}[t]
    \centering
    \includegraphics[width=\linewidth]{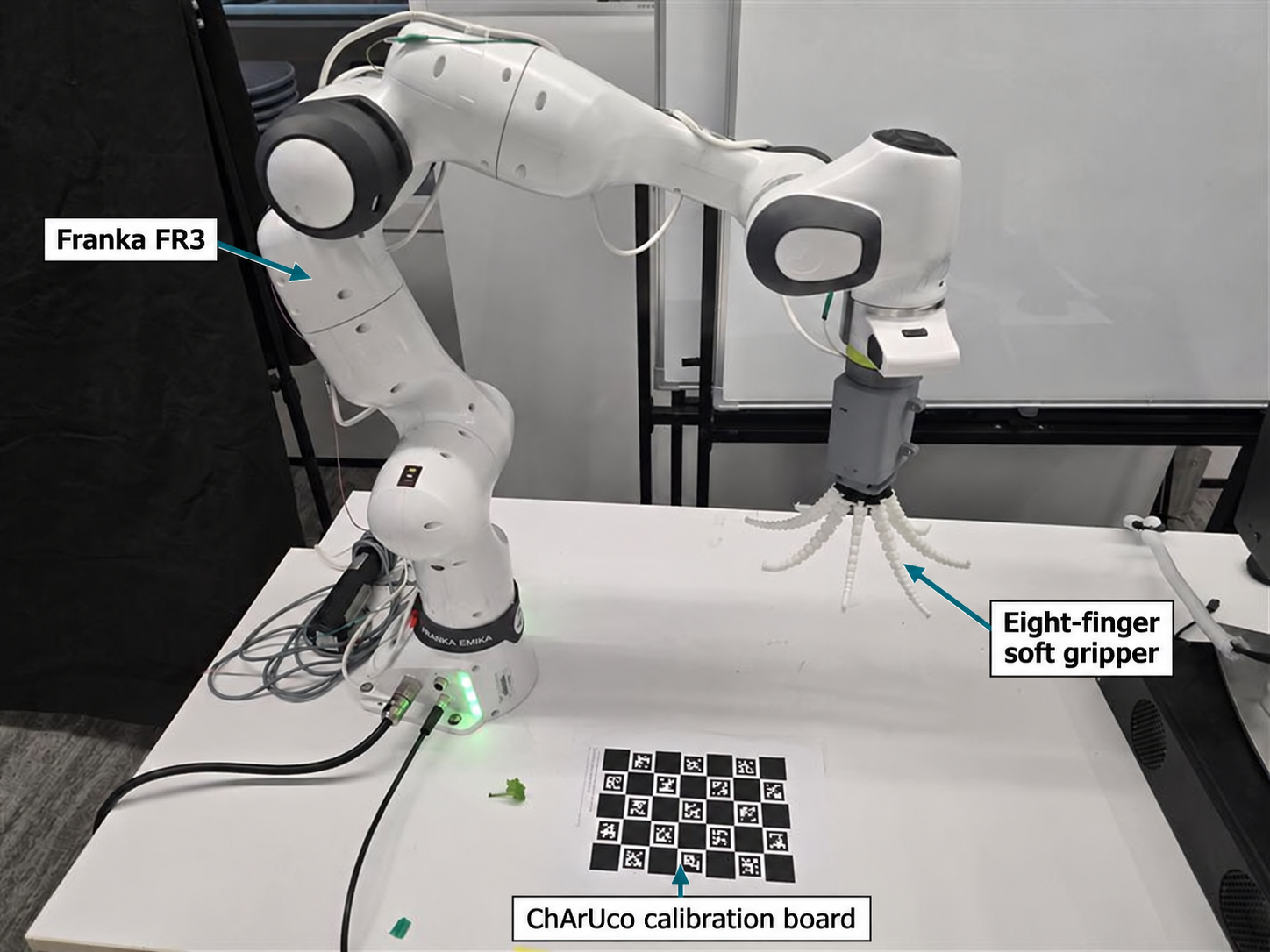}
    \caption{Primary experimental platform: a Franka
    Research~3 with the eight-finger soft wrapping gripper.
    An external RGB-D camera, outside this crop, observes
    the tabletop before execution.}
    \label{fig:setup}
\end{figure}

\begin{figure}[t]
    \centering
    \includegraphics[width=\linewidth]{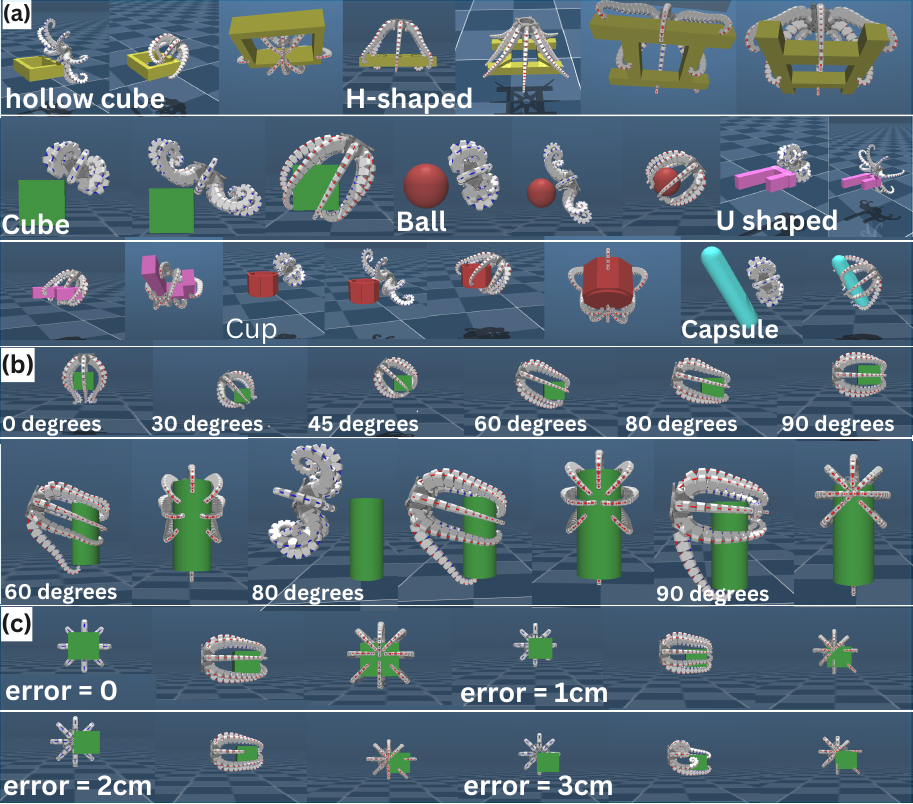}
    \caption{Qualitative MuJoCo examples of the gripper
    model. (a) Enclosure of seven object geometries.
    (b) Different relative orientations.
    (c) Displayed position offsets of 0--3~cm.}
    \label{fig:mujoco_gripper}
\end{figure}

We evaluate YOMO against stop-and-grasp on the same Franka
Research 3 and soft gripper. A matched simulation study
examines how closing time affects retention under shared
commanded arm trajectories.
The contributions of this work are:
\begin{itemize}

\item \textbf{Grasping during continuous arm motion:}
We introduce YOMO, a grasping strategy that coordinates
a preplanned Cartesian arm trajectory with anticipatory
soft-gripper closure. The robot acquires an initially
stationary object while continuing toward the transport
goal, without stopping at the grasp pose.

\item \textbf{Geometry-based coordination without online
replanning:}
Observed object geometry determines the grasp via point
and a diameter-dependent closing schedule referenced to
the planned via-arrival time. The trajectory and closing
schedule remain fixed during acquisition, while the
compliant fingers progressively wrap around the object
as the arm advances.

\item \textbf{Physical validation and controlled timing
evaluation:}
A 120-trial FR3 comparison demonstrates 93.3\% grasp
success and a 60.6\% reduction in mean motion-to-goal
time relative to stop-and-grasp. An additional 180-trial
matched simulation study evaluates the effect of closing
time on object retention under shared commanded arm
trajectories.

\end{itemize}
\section{Related Work}
\label{sec:related}

\begin{figure*}[t]
    \centering
    \includegraphics[width=\linewidth]{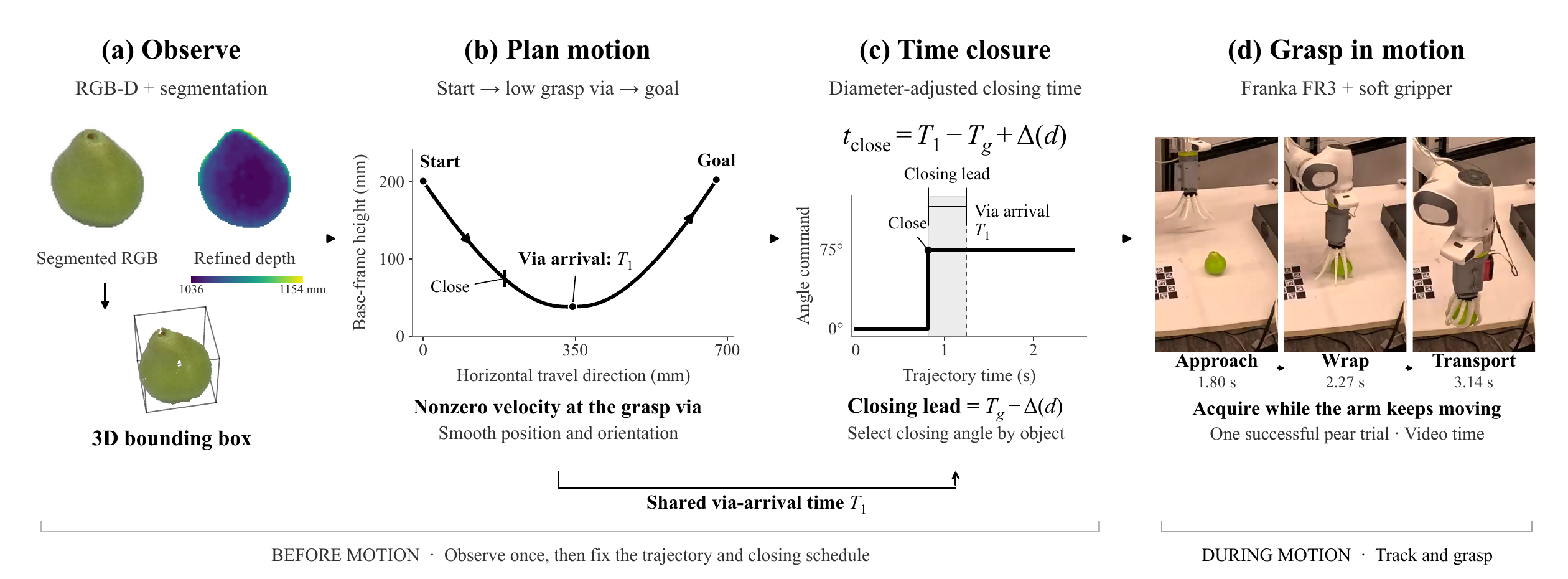}
    \caption{YOMO planning and execution for one successful pear trial.
    (a) Segmented RGB, refined depth, and 3D geometry.
    (b) Continuous commanded Cartesian path through the grasp via point.
    (c) Anticipatory closing schedule.
    (d) Recorded approach, wrapping, and transport.
    Here, $T_1$ is the planned via-arrival time, $T_g$ is the nominal
    gripper closing duration used for scheduling, $d$ is the estimated
    object diameter used by the scheduler, $\Delta(d)$ is the applied
    diameter-dependent timing correction, and $t_{\mathrm{close}}$ is
    the scheduled closing-command time.
    The closing lead, $T_1-t_{\mathrm{close}}=T_g-\Delta(d)$, is the
    interval from the closing command to planned via arrival.
    $T_1$ and $t_{\mathrm{close}}$ are referenced to the start of the
    commanded trajectory; frame timestamps show elapsed video time.}
    \label{fig:pipeline}
\end{figure*}

\subsection{Coordinating Arm Motion and Gripper Closure}

Acquisition during motion has been approached through
mechanical responses, reactive control, and learned policies.
Lin et al. demonstrated a soft gripper whose bistable closure
is triggered by contact as the arm moves onto a stationary
object without stopping~\cite{Lin2021HSG}.
FinFix combines compliant fingers with a contact-reactive
closing mechanism for rapid handling of fragile objects;
its experimental system also commands the arm to stop
on contact~\cite{Heeringa2023FinFix}.

For arm--hand coordination, Shukla and Billard learned
coupled dynamical systems that adapt to grasp
perturbations~\cite{Shukla2012Coupled}. Koyama et al.
coordinated arm positioning, wrist orientation, and finger
preshaping using high-speed fingertip proximity
sensing~\cite{Koyama2019Integrated}. Finger Flow generates
reactive reaching and grasping using visual and arm--finger
position feedback~\cite{FingerFlow2026}. Learning-based
approaches include She et al.'s geometric representation of
gripper--object interaction for dexterous reaching and
grasping~\cite{She2022Reaching}, and DextrAH-G's combination
of reinforcement learning and geometric fabrics for
vision-based arm--hand control~\cite{Lum2025DextrAHG}.

These studies establish acquisition as a coordinated process.
YOMO instead uses a fixed, preplanned coupling: object
geometry defines where the gripper passes, and the planned
via-arrival time determines when soft-gripper closure begins.
Robot-state feedback supports tracking, while object and
contact observations do not update the acquisition commands.

\subsection{Compliant Grasping and Contact Adaptation}

Soft grippers accommodate object geometry through mechanical
deformation, using diverse structures and actuation
mechanisms~\cite{Shintake2018SoftGrippers}. The SDM Hand
demonstrates compliance and underactuation under positioning
uncertainty~\cite{Dollar2010SDM}, and RBO Hand~2 achieves
diverse grasps with compliant pneumatic fingers~\cite{Deimel2016Compliant}.
FROG supports gentle and strong grasping through cable-driven
soft fingers~\cite{Xie2024Strong}. Environmental constraints
can also guide acquisition by changing the relative hand--object
configuration during contact~\cite{Eppner2015Constraints}.
In YOMO, wrapping develops while the gripper and contacted
object move during acquisition.

\subsection{SpiRobs and Soft Wrapping Grippers}

Becker et al. demonstrated grasping through the collective
entanglement of actively curling soft filaments~\cite{Becker2022Entanglement}.
Wang et al. introduced logarithmic spiral-shaped SpiRobs
and an arm-mounted array for grasping through
entanglement~\cite{Wang2025SpiRobs}. These designs establish
the mechanical basis for wrapping with limited actuation.
YOMO uses eight SpiRobs-based fingers with common tendon
closure and spring-assisted reopening. Building on that
mechanism, we study geometry-based trajectory and closure
coordination during continuous transport, with a physical
stop-and-grasp comparison and a controlled timing study.

\section{Task and Hardware}
\label{sec:hardware}

\subsection{Task Definition}

A fixed-base manipulator must acquire an initially stationary
object resting freely on a table and retain it through arrival
at a transport goal. Contact-induced object translation and
rotation are allowed. YOMO passes through the grasp region
without a commanded acquisition dwell. Stop-and-grasp closes
the same gripper during a stationary acquisition phase.
We evaluate grasp success and measured motion-to-goal time.

\subsection{Soft Wrapping Gripper}

Eight segmented SpiRobs-based fingers~\cite{Wang2025SpiRobs}
are arranged radially around a common hub. Each finger has
two opposing tendon paths. A common servo tensions the closing
tendons to bend the fingers. Passive opening springs acting
through the opposing tendon paths yield during bending,
allowing the soft fingers to adopt spiral shapes and wrap
around objects. The springs maintain tendon tension during
wrapping and reopen the fingers when closing tension is released.
Figure~\ref{fig:mujoco_gripper} illustrates wrapping around
several object shapes in MuJoCo, including examples with
different relative orientations and position offsets.

\subsection{Experimental Platform}

The primary system uses a seven-joint Franka Research~3
(FR3) and an Intel RealSense D435i RGB-D camera
(Fig.~\ref{fig:setup}). Observation and planning precede
execution. Both methods send Cartesian-pose commands through
\texttt{libfranka}, using the robot's internal Cartesian
impedance controller at a nominal 1~kHz.

The arm tracks the preplanned trajectory using
robot-state feedback.

\section{Preplanned Motion and Gripper Coordination}
\label{sec:method}

Figure~\ref{fig:pipeline} summarizes the geometry, motion,
and timing calculations that coordinate enclosure during
continuous transport.

\subsection{Object Observation and Grasp Via Point}

The operator selects the target in an RGB image.
SAM2~\cite{ravi2024sam2segmentimages} provides its segmentation
mask, and LingBot-Depth~\cite{tan2026maskeddepthmodelingspatial}
refines the depth used to reconstruct the object geometry.
Calibration using the fixed tabletop ChArUco board transforms
the reconstructed geometry into the robot base frame.
A fresh observation is obtained before each trial.

The geometric front end estimates a bounding box aligned
with the tabletop normal. The diameter used for closing-time
scheduling is $d=\min(\ell,w)$, where $\ell$ and $w$ are the
box's two horizontal side lengths. Let $\mathbf{p}_{\rm top}$
denote its top-face center, $h$ its height, and $\mathbf{a}_h$
the upward unit height axis. The grasp via position is
\begin{equation}
    \mathbf{p}_v =
    \mathbf{p}_{\rm top}-rh\mathbf{a}_h+\mathbf{e},
    \label{eq:via}
\end{equation}
where $r$ specifies the fraction of the box height measured
downward from its top. We use $r=0.8$.
The vector $\mathbf{e}=(e_x,e_y,0)^\top$ represents the planar
perturbation applied during evaluation and is zero in the
unperturbed condition. All positions are expressed in the
robot base frame. The additional tool-offset correction
used in these trials is zero.

\begin{figure*}[!t]
  \centering
  \includegraphics[width=0.7\linewidth]
  {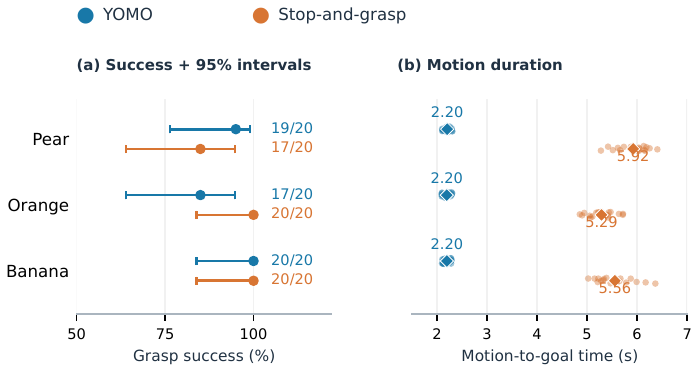}
    \caption{FR3 results with 20 trials per method and object.
    (a) Grasp success counts and percentages; horizontal
    bars show 95\% confidence intervals, indicating
    uncertainty in the estimated success rates.
    (b) Measured motion-to-goal time; points show individual
    trials and diamonds show object means.}
  \label{fig:results}
\end{figure*}

\subsection{Cartesian Motion through the Grasp Region}

Let $\mathbf{p}_s$ and $\mathbf{p}_g$ denote the measured
start position and requested goal position. Two quintic
segments connect $\mathbf{p}_s$ to $\mathbf{p}_v$ and
$\mathbf{p}_v$ to $\mathbf{p}_g$, with durations $T_1$ and
$T_2$, respectively. Commanded velocity and acceleration
are zero at the start and goal.

At the via point, the segments share a nonzero velocity
and zero acceleration. This preserves continuity of position,
velocity, and acceleration while avoiding a commanded stop
at acquisition. Define the straight-line distances
$L_1=\|\mathbf{p}_v-\mathbf{p}_s\|$ and
$L_2=\|\mathbf{p}_g-\mathbf{p}_v\|$, and the unit directions
\[
    \mathbf{u}_1 =
    \frac{\mathbf{p}_v-\mathbf{p}_s}{L_1},
    \qquad
    \mathbf{u}_2 =
    \frac{\mathbf{p}_g-\mathbf{p}_v}{L_2}.
\]
The via velocity follows the bisector of these directions:
\begin{equation}
    \begin{aligned}
        \mathbf{v}_v &=
        v\frac{\mathbf{u}_1+\mathbf{u}_2}
        {\|\mathbf{u}_1+\mathbf{u}_2\|},\\
        T_1 &= L_1/v,\qquad T_2=L_2/v.
    \end{aligned}
    \label{eq:via_velocity}
\end{equation}

Here, $v$ is a reference planning speed that determines
the segment durations and via velocity. Its initial value
is the smaller of $L_1/\widehat{T}_1$ and
$L_2/\widehat{T}_2$, where $\widehat{T}_1$ and
$\widehat{T}_2$ are the requested segment durations.

Before execution, the trajectory is checked against
fixed translational speed and acceleration limits and
an angular-speed limit. Both segment durations are
increased together as needed, and the trajectory is
recomputed. Both methods use the same limits and
adjustment procedure.

Standard quintic interpolation determines each segment
from its endpoint position, velocity, and acceleration.
Orientation uses spherical linear interpolation between
the start and goal quaternions, with a smooth quintic timing
law over $T_1+T_2$. The orientation at the grasp via point
therefore follows this start-to-goal interpolation.

\subsection{Diameter-Dependent Closing Schedule}

From an open configuration, the fingers must move farther
inward to enclose smaller objects, motivating earlier
actuation. Larger objects require less inward motion;
later actuation preserves room for their entry. This
geometric rationale defines the closing schedule relative
to planned via arrival:
\begin{equation}
    t_{\mathrm{close}} = T_1-T_g+\Delta(d),
    \label{eq:close}
\end{equation}
where $T_g$ is the nominal gripper-motion duration used by the
scheduler, and $\Delta(d)$ is an object-size
correction. Time is measured from the start of the commanded
trajectory. A positive correction starts
closing later; a negative correction starts it earlier.

Let $d$ be the estimated diameter limited to the interval
$[d_{\min},d_{\max}]$, and let $d_0$ be a reference diameter.
The unclipped correction is
\begin{equation}
    \Delta_{\mathrm{raw}}(d)=T_g\lambda
    \begin{cases}
        \displaystyle
        \frac{d(d-d_0)}{d_{\min}(d_0-d_{\min})},
        & d<d_0,\\[6pt]
        \displaystyle
        \frac{d(d-d_0)}{d_{\max}(d_{\max}-d_0)},
        & d\geq d_0.
    \end{cases}
    \label{eq:diameter_timing}
\end{equation}
The applied correction $\Delta(d)$ is
$\Delta_{\mathrm{raw}}(d)$ limited to
$[-\Delta_{\max},\Delta_{\max}]$.

The scheduler uses $T_g=0.55$~s, the dimensionless
scale $\lambda=0.5$, $d_{\min}=0.020$~m,
$d_0=0.030$~m, $d_{\max}=0.085$~m, and
$\Delta_{\max}=0.20$~s. The diameter settings, scale, and
cap are inherited empirical controller settings used across
all three physical objects.
The correction is zero at $d_0$; the two branches normalize
the diameter ranges to unclipped endpoint corrections of
$-T_g\lambda$ and $+T_g\lambda$. Clipping bounds the influence
of object size. Recorded scheduled closing leads span
350--487~ms.

The closing angle is manually configured and reported with
the experimental settings. After the commanded transport
trajectory ends, the arm holds the goal pose and the gripper
receives an opening command after a configured 0.5~s delay.

\begin{figure*}[!t]
  \centering
  \includegraphics[width=\linewidth]{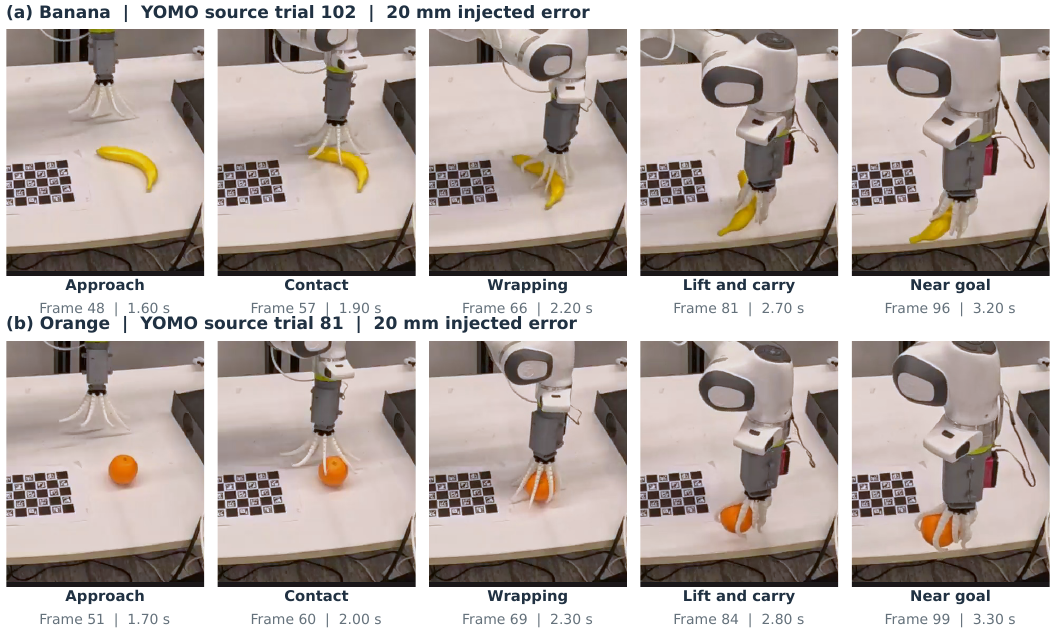}
  \caption{Successful YOMO acquisitions of (a) a banana and
  (b) an orange with 20~mm injected planar error. The fingers
  progressively enclose the object during arm motion, followed
  by lifting and transport. Initial contact also translates
  and rotates the banana. Frames come from recorded executions;
  displayed times are relative to each clip's start.}
  \label{fig:video}
\end{figure*}

\subsection{Stop-and-Grasp Execution}

The comparison method constructs its grasp via point from
the observed geometry using the same target-selection rule.
Two quintic translation segments connect start, via, and
goal, with zero commanded velocity and acceleration at
the via point. Its orientation interpolation reaches the
requested goal orientation during approach and retains
that orientation during transport.

At the via point, the arm settles before gripper closure is
commanded. It holds the acquisition pose for a configured
closing interval and resumes transport once that interval
has elapsed and the settling condition is satisfied.

For both methods, the arm tracks Cartesian-pose commands
through the controller described in
Section~\ref{sec:hardware}. Gripper events follow the
execution schedule; object observations and physical
contact events do not update the planned motion.

\section{Experimental Evaluation}
\label{sec:results}

The evaluation combines a physical YOMO versus stop-and-grasp
comparison with a controlled simulation of closing time.

\subsection{Experimental Protocol}

Pear, orange, and banana are each tested with both methods
at injected planar errors of 0 and 20~mm. Ten trials per
object--method--error condition give 120 trials, with 60
executions per method. The perturbation shifts the planned
grasp via point horizontally while preserving its height;
its magnitude is the Euclidean length of the added offset.
Zero added error uses the observed geometry directly.

The 60 scheduled pairs share object, error vector, and
repetition index. Method order is randomized, with each
method executed first in 30 pairs. The object is placed
and observed again before every execution. Both methods
share the arm, gripper, perception procedure, grasp-height
rule, and requested goal pose.

Angles were fixed at 75$^\circ$ for pear and 85$^\circ$ for banana;
orange used 60/65/75$^\circ$ in 2/15/3 YOMO trials and 2/16/2
stop-and-grasp trials, respectively, with one pair differing in angle.
YOMO uses the nominal $T_g=0.55$~s schedule; stop-and-grasp
uses configured setting-dependent closure waits of 0.700--0.804~s. All recorded
outcomes, including unsuccessful grasps, are retained.

\subsection{Evaluation Metrics}

\paragraph{Grasp success}
A trial succeeds when the object is acquired and retained
through goal arrival. We report successes over attempted
trials and 95\% confidence intervals calculated using
the Wilson score method.

\paragraph{Motion-to-goal time}
Time is measured from arm-motion onset to goal arrival
within 20~mm and 5$^\circ$ of the goal, confirmed by a 50~ms stay
using recorded robot states and the robot clock.
It includes approach, acquisition waits, and transport. It excludes
observation, planning, release, and recovery.
The same measurement procedure is used for both methods,
including unsuccessful trials.

\paragraph{Motion during scheduled closure}
For each trial, we calculate mean end-effector translational
speed over the $T_g=0.55$~s window beginning at the closing command.
Speed is estimated from measured tool positions using finite
differences spanning up to 5~ms on each side of a sample.
This common window is defined by command timing.

\subsection{Acquisition during Arm Motion}
\label{sec:video}

Recorded executions show wrapping, lifting, and transport
during arm motion, including contact-induced translation
and rotation of the banana (Fig.~\ref{fig:video}). Across
60 trials per method, mean per-trial closing-window speed is
0.355~m/s for YOMO and 0.00143~m/s for stop-and-grasp. YOMO's lowest sampled
closing-window speed is 0.254~m/s.

\begin{figure}[!t]
  \centering
  \includegraphics[width=\columnwidth]{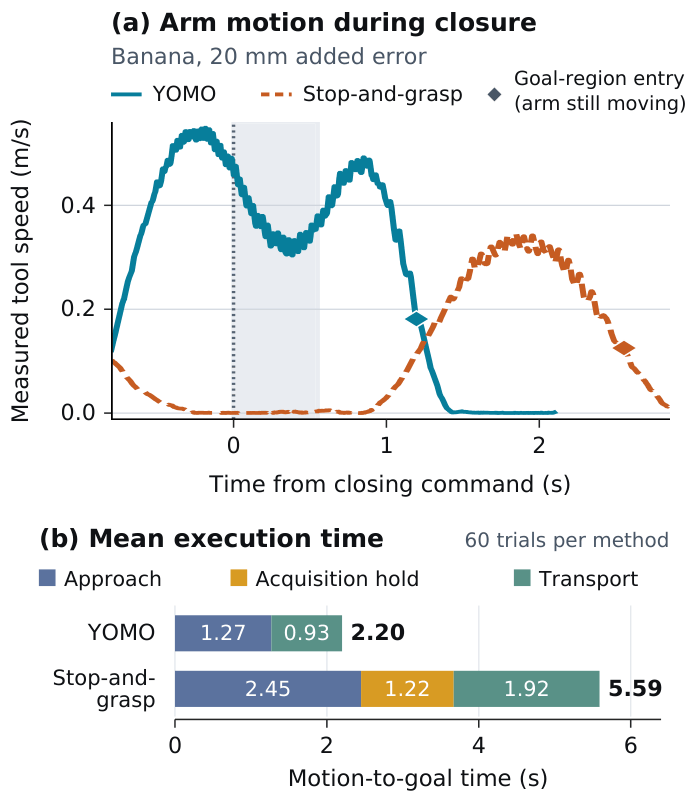}
  \caption{Measured FR3 motion. (a) Successful banana trials
  at 20~mm planar error, aligned to each closing command
  ($t=0$). Shading marks the $T_g=0.55$~s closing window;
  diamonds mark measured entry into the goal region,
before the arm stops. (b) Mean approach,
  acquisition wait, and transport durations over all 60 trials
  per method. Bar labels give seconds; bold values give total
  motion-to-goal time.}
  \label{fig:measured_acquisition}
\end{figure}

Together, the observed wrapping and measured translation
support the intended coordination: nonzero via velocity
in Eq.~\eqref{eq:via_velocity} maintains passage through
the grasp region, while Eq.~\eqref{eq:close} initiates
closure beforehand. The banana example in
Fig.~\ref{fig:measured_acquisition}(a) shows this overlap;
the baseline exhibits a near-zero-speed interval before
transport resumes.

\subsection{Grasp Success and Motion Time}

YOMO succeeds in 56/60 trials (93.3\%), compared with
57/60 (95.0\%) for stop-and-grasp, with respective 95\%
confidence intervals of 84.1--97.4\% and 86.3--98.3\%.
Successes for pear, orange, and banana are 19/20, 17/20,
and 20/20 for YOMO, and 17/20, 20/20, and 20/20 for the
baseline (Fig.~\ref{fig:results}(a)). These observed rates
support continuous acquisition with high success, but do
not establish equivalent reliability. Wrapping may
accommodate relative object motion; the same-gripper
comparison does not isolate compliance.

Mean motion-to-goal time decreases from 5.59 to 2.20~s,
a 60.6\% reduction, with lower means for every object
(Fig.~\ref{fig:results}(b)). Figure~\ref{fig:measured_acquisition}(b)
reports approach, acquisition hold, and transport durations
of 1.27/0/0.93~s for YOMO and 2.45/1.22/1.92~s for
stop-and-grasp. The gain reflects the complete execution
strategies: YOMO overlaps closure with motion and
distributes reorientation across approach and transport;
the baseline completes reorientation during approach.
Under the common angular-speed bound, mean planned moving
durations are 2.56 and 4.91~s. Planned durations cover the
complete commanded motion; measured times run from detected
motion onset to entry into the common goal region.
The time saving therefore cannot be attributed to removal
of the acquisition hold alone.

Both methods succeed in 53 scheduled pairs; YOMO alone
succeeds in three and the baseline alone in four.
In YOMO's failures, three oranges move ahead of the fingers
and roll out, and one pear is swept toward the table edge
before enclosure. These sequences expose a limitation of
fixed acquisition commands: contact-induced object motion
does not trigger replanning or recovery. The three baseline
pear failures involve lateral escape from the closing
fingers, showing that stopping the arm does not guarantee
enclosure.

\subsection{Response to Injected Planar Error}

At 20~mm added error, both methods succeed in 29/30 trials
(96.7\%). YOMO achieves 10/10 pear, 9/10 orange, and
10/10 banana successes (Table~\ref{tab:error}). With no
added error, YOMO succeeds in 27/30 trials and
stop-and-grasp in 28/30. This supports moving acquisition
under the tested perturbation, consistent with compliant
wrapping around displaced contacts. Ten trials per
object--method--error condition do not establish that
adding error improves grasping or that tolerance extends
to larger offsets.

\begin{table}[t]
\centering
\caption{Physical grasp successes/trials, grouped by
added planar error. Each success count is based on
ten trials.}
\label{tab:error}
\small
\setlength{\tabcolsep}{4pt}
\renewcommand{\arraystretch}{1.1}
\begin{tabular*}{\columnwidth}
{@{\extracolsep{\fill}}lcc@{}}
\toprule
Object & YOMO & Stop-and-grasp \\
\midrule
\multicolumn{3}{@{}l}{\textbf{No added planar error}} \\
\addlinespace[2pt]
Pear   & 9/10  & 8/10  \\
Orange & 8/10  & 10/10 \\
Banana & 10/10 & 10/10 \\
\addlinespace[6pt]
\multicolumn{3}{@{}l}{\textbf{20~mm added planar error}} \\
\addlinespace[2pt]
Pear   & 10/10 & 9/10  \\
Orange & 9/10  & 10/10 \\
Banana & 10/10 & 10/10 \\
\bottomrule
\end{tabular*}
\end{table}

\subsection{Controlled Closing-Time Evaluation in Simulation}
\label{sec:simulation_timing}

\begin{figure*}[!t]
\centering
\includegraphics[width=\linewidth]{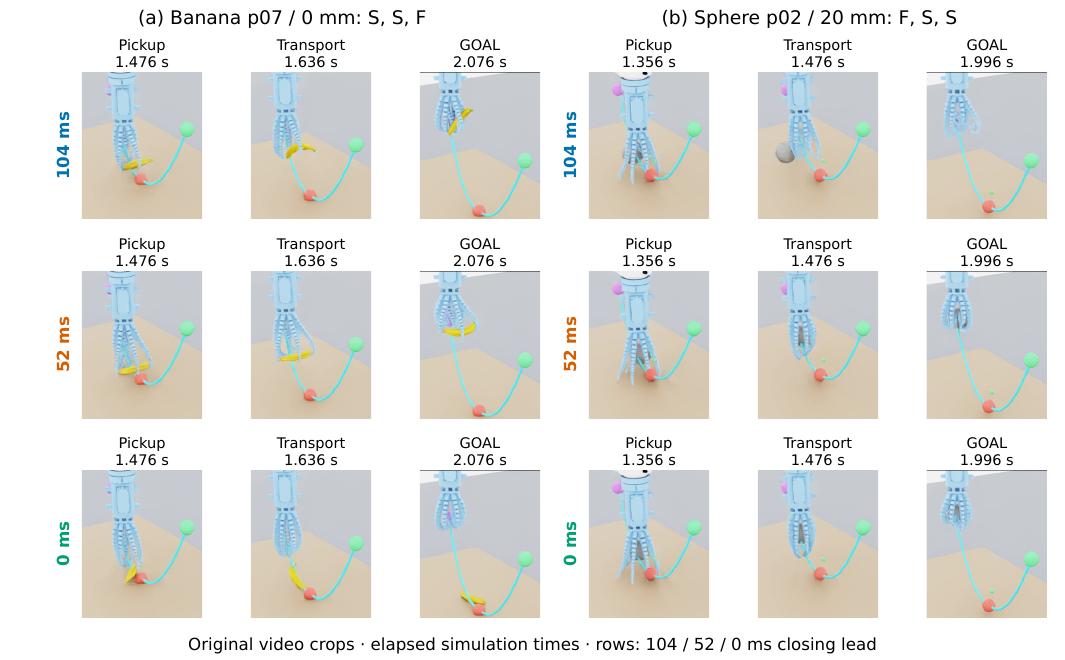}
\caption{Matched simulation outcomes under 104, 52, and
0~ms requested closing leads (rows, top to bottom). (a) Banana with
no added error: both anticipatory schedules retain the
object; at-via closure lifts one end before downward
rotation and escape.
(b) Sphere with 20~mm error: the 104~ms lead loses a
partial side pickup, while later closure maintains enclosure.
S/F denotes primary success/failure. Columns show pickup,
transport, and goal-period frames. Times are elapsed
simulation capture times. Colored spheres and the cyan
curve mark the planned trajectory.}
\label{fig:simulation_frames}
\end{figure*}

We evaluate the effect of closing time in Isaac Sim using
three requested closing leads: 104, 52, and 0~ms before
planned via arrival. The objects are a 40~mm cube, a
60~mm sphere, and a 100~mm-long banana. Ten placements
per object, each tested with 0 and 20~mm added planar
error, give 60 matched scenes. Each scene is executed
with all three schedules, producing 180 trials.

Within each matched triplet, the initial states, commanded
arm trajectory, gripper actuation profile, controller,
and physics settings are identical. Only the requested
closing lead changes, and schedule order is randomized.
Success requires acquisition, lifting, and retention
through the end of scheduled transport. Outcomes are
assessed from recorded videos and object-state measurements;
release is outside the primary outcome.

\begin{table}[t]
\centering
\caption{Simulation grasp successes/trials under three
closing schedules, grouped by added planar error.
Overall results pool both error conditions.}
\label{tab:simulation}
\small
\setlength{\tabcolsep}{4pt}
\renewcommand{\arraystretch}{1.1}

\begin{tabular*}{\columnwidth}
{@{\extracolsep{\fill}}lccc@{}}
\toprule
 & \multicolumn{3}{c}{Requested closing lead (ms)} \\
\cmidrule(lr){2-4}
Object & 104 & 52 & 0 \\
\midrule

\multicolumn{4}{@{}l}{\textbf{No added planar error}} \\
\addlinespace[2pt]
Cube   & 10/10 & 10/10 & 9/10 \\
Sphere & 7/10  & 8/10  & 8/10 \\
Banana & 10/10 & 10/10 & 8/10 \\

\addlinespace[6pt]
\multicolumn{4}{@{}l}{\textbf{20~mm added planar error}} \\
\addlinespace[2pt]
Cube   & 10/10 & 10/10 & 10/10 \\
Sphere & 8/10  & 9/10  & 9/10 \\
Banana & 10/10 & 9/10  & 9/10 \\

\midrule
\textbf{Overall}
 & \textbf{55/60} & \textbf{56/60} & \textbf{53/60} \\
Success rate & 91.7\% & 93.3\% & 88.3\% \\
\bottomrule
\end{tabular*}
\end{table}

The 104, 52, and 0~ms leads achieve 55/60, 56/60, and
53/60 successes (Table~\ref{tab:simulation}). Fifty scenes
succeed under all schedules, three fail under all, and
seven change outcome. The 52~ms lead succeeds in four
scenes where at-via closure fails; the reverse occurs in one.
The matched design links these outcome changes specifically
to closing time within the simulated setup.

\begin{figure}[t]
\centering
\includegraphics[width=\columnwidth]{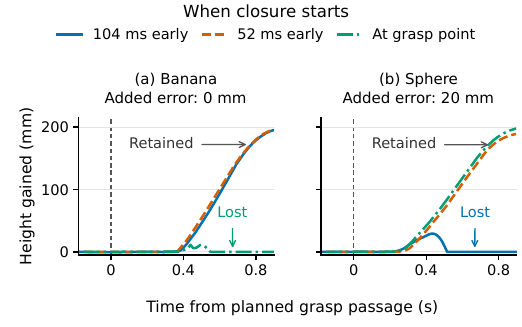}
\caption{Effect of closing time on object lifting in two
simulated scenes. Rising curves show continued lifting;
curves returning to zero show object loss. The banana is
retained with 104 or 52~ms early closure; the sphere with
52~ms early closure or closure at planned via time.
Within each scene, all schedules share the commanded arm
path. Height tracks the object's bottom relative to its
starting level; time zero marks planned grasp passage.}
\label{fig:simulation_lift}
\end{figure}

Figure~\ref{fig:simulation_frames} illustrates the timing
trade-off. For the banana, both anticipatory schedules
maintain enclosure during lifting and transport. With
closure at planned via time, one end lifts briefly before
the banana rotates downward and escapes. For the offset
sphere, the 104~ms lead produces a partial side pickup
that loses support; later closure allows entry between
the fingers and sustained enclosure. The height traces
in Fig.~\ref{fig:simulation_lift} distinguish sustained
lifting from brief pickups followed by object loss.

These cases are consistent with balancing time for enclosure
against clearance for object entry; earlier closure is not
uniformly better. They support the importance of timing
relative to planned grasp passage. Because this study
compares fixed leads, it does not isolate the benefit of
the diameter-dependent correction in
Eq.~\eqref{eq:diameter_timing}.

\section{Discussion and Limitations}
\label{sec:discussion}

YOMO demonstrates continuous acquisition with high observed grasp success and shorter motion-to-goal time through coordinated arm motion and soft-gripper closure. The measured improvement reflects the complete execution strategy rather than closure overlap alone. Evaluation is limited to three objects and two planar-error magnitudes, so broader robustness remains to be established. Fixed acquisition commands also prevent active recovery when contact displaces an object beyond the fingers. The matched simulation supports the importance of closing time but does not isolate the benefit of the diameter-dependent correction. Future work should evaluate this correction directly, broaden object and surface coverage, and incorporate selective feedback for recovery.

\section{Conclusion}

YOMO combines continuous Cartesian motion, anticipatory
closure, and compliant wrapping for acquisition during
transport. In the 120-trial FR3 comparison, YOMO achieves 93.3\%
grasp success while reducing mean motion-to-goal time by
60.6\% relative to stop-and-grasp. The 180-trial matched
simulation study connects closing time to enclosure and
retention. These results demonstrate fast acquisition
during continued arm motion and motivate selective
feedback for recovery from object escape.


\end{document}